\documentclass[letterpaper]{article} 
\usepackage{aaai2027}  
\usepackage[hyphens]{url}  
\usepackage{graphicx} 
\usepackage{natbib}  
\usepackage{bibunits}
\defaultbibliographystyle{aaai2027}
\usepackage{caption} 
\usepackage{algorithm}
\usepackage{algorithmic}
\usepackage{multirow}
\usepackage{pifont}
\usepackage{amsmath}
\usepackage{amssymb}
\usepackage[table]{xcolor}
\usepackage{newfloat}
\usepackage{listings}
\DeclareCaptionStyle{ruled}{labelfont=normalfont,labelsep=colon,strut=off} 
\floatstyle{ruled}
\newfloat{listing}{tb}{lst}{}
\floatname{listing}{Listing}

\usepackage{booktabs}

\title{SCI: Style Confounder Intervention for Cross-Domain Few-Shot Medical Image Segmentation}
\newcommand{\SCIAuthorNames}[1]{
    Chao Fan\textsuperscript{\rm 1},
    Xibin Jia\textsuperscript{\rm 1}#1,
    Shaowu Xu\textsuperscript{\rm 2},
    Hongyuan Yu\textsuperscript{\rm 3},
    Zhenghan Yang\textsuperscript{\rm 4}
}
\newcommand{\SCIAffiliations}{
    \textsuperscript{\rm 1}College of Computer Science, Beijing University of Technology, China\\
    \textsuperscript{\rm 2}School of Artificial Intelligence, Hainan Normal University, China\\
    \textsuperscript{\rm 3}Xiaomi Inc, China\\
    \textsuperscript{\rm 4}Capital Medical University Affiliated Beijing Friendship Hospital, China\\
    \{chao.fancripac, yuhyuan1995\}@gmail.com, jiaxibin@bjut.edu.cn, swxu@hainnu.edu.cn, yangzhenghan@vip.163.com
}
\author{\SCIAuthorNames{\corresponding}}
\affiliations{\SCIAffiliations}

\newcommand{\SCIAppendixTitle}{Appendix to “SCI: Style Confounder Intervention for Cross-Domain Few-Shot Medical Image Segmentation”}
\newcommand{\MakeSCIAppendixTitle}{%
    \twocolumn[%
        \vbox{%
            \hsize\textwidth
            \linewidth\hsize
            \centering
            \vskip 0.625in
            {\LARGE\bfseries \SCIAppendixTitle\par}%
            \vskip 0.1in
            {\Large\bfseries \SCIAuthorNames{\textsuperscript{*}}\par}%
            \vskip .2em
            {\normalsize \SCIAffiliations\par}%
            \vskip 1em
        }%
    ]%
    \begingroup
        \renewcommand{\thefootnote}{\fnsymbol{footnote}}%
        \footnotetext[1]{Corresponding author.}%
    \endgroup
}

\begin{document}

\maketitle
\begin{bibunit}
\let\cite\citep

\begin{abstract}
Despite recent advances in cross-domain few-shot medical image segmentation, existing methods primarily rely on statistical correlations while overlooking the causal mechanisms underlying segmentation predictions. Consequently, models tend to exploit domain-specific style cues as shortcuts, leading to poor generalization to unseen domains.
In this paper, we propose \textbf{S}tyle \textbf{C}onfounder \textbf{I}ntervention (\textbf{SCI}), a causal framework that models domain styles as confounding factors and approximates backdoor adjustment to mitigate their spurious effects on segmentation.
SCI comprises three tightly coupled components: a Style Confounder Bank (SCB), Feature-level Style Intervention (FSI), and Causal Representation Alignment (CRA). SCB approximates the latent distribution of style confounders and provides diverse intervention candidates. Based on these candidates, FSI adaptively intervenes on support and query features to produce style-intervened representations while preserving anatomical semantics. CRA further reinforces the intervention by enforcing consistency between the original and intervened branches at both the prototype and prediction levels.
Together, these components promote anatomy-driven segmentation and reduce reliance on domain-specific shortcuts. Extensive experiments on three widely used benchmarks demonstrate the effectiveness of our method.
\end{abstract}

\section{Introduction}
Few-Shot Medical Image Segmentation (FSMIS) aims to alleviate the dependence of conventional segmentation models~\cite{ronneberger2015u,isensee2021nnu,fan2025slicemamba} on large-scale expert annotations. Existing FSMIS methods~\cite{zhu2023few,ouyang2020self,fan2025spenet,cheng2024few,cheng2025dual} typically adopt meta-learning strategies to transfer knowledge from annotated base classes to novel classes with limited labeled samples. However, most of them implicitly assume that training and testing data follow similar distributions, which is often violated in clinical practice due to variations in imaging modalities, scanners, and acquisition protocols. These challenges motivate Cross-Domain Few-Shot Medical Image Segmentation (CD-FSMIS), in which a model trained on source-domain data must segment novel target classes in an unseen domain using only a few annotated support samples.
\begin{figure}[t]
	\centering
	\includegraphics[width=0.95\linewidth]{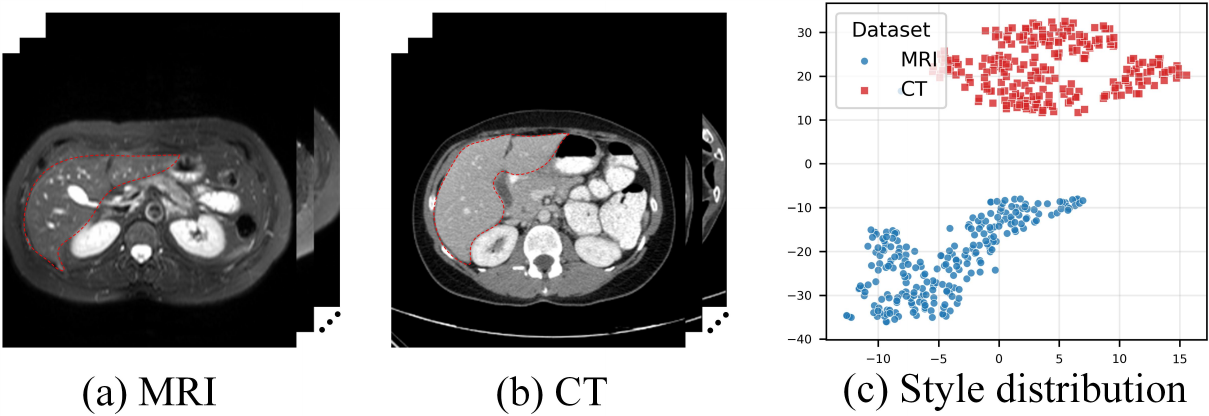}
	\caption{Liver regions (highlighted by red dashed boxes) in (a) MRI and (b) CT exhibit consistent anatomical structures across domains, whereas their corresponding (c) style distributions (t-SNE) differ significantly.}
	\label{fig:motivation}
\end{figure}

Existing CD-FSMIS methods mainly improve cross-domain generalization by designing sophisticated support-query matching mechanisms~\cite{zhu2025cross,zhu2025robustemd} or learning domain-robust feature transformations~\cite{bo2025famnet,bo2025contrastive}. Although effective, these methods primarily optimize the statistical correlations between image features and segmentation masks, without explicitly disentangling the causal factors that should determine segmentation.
As illustrated in Fig.~\ref{fig:motivation}, images from different domains exhibit markedly different visual styles, while their underlying anatomical semantics remain relatively consistent. In principle, the segmentation mask should be causally determined by anatomical content rather than domain-specific appearance. Under the limited-source training setting, however, anatomical content and domain style are statistically entangled in support-query pairs. This entanglement make style cues spuriously correlated with segmentation results, encouraging models to exploit domain-specific shortcuts rather than learning anatomy-driven representations. Once the model is deployed to an unseen domain with shifted style distributions, such shortcuts become unreliable and significantly degrade segmentation performance.

To address this challenge, we propose Style Confounder Intervention (SCI), a novel causal framework for CD-FSMIS. SCI models domain-specific styles as confounders and approximates backdoor adjustment through feature-level, content-preserving style interventions, thereby alleviating style-induced performance degradation under domain shifts. Its central idea is to expose the model to diverse style interventions while preserving anatomical semantics, encouraging segmentation predictions to rely on causally relevant anatomical evidence. SCI comprises three tightly coupled components: the Style Confounder Bank (SCB), Feature-level Style Intervention (FSI), and Causal Representation Alignment (CRA).
First, SCB approximates the latent style-confounder distribution by maintaining a dynamic style bank built from shallow-layer feature statistics, where low-level appearance cues such as intensity, contrast, and texture are more explicitly encoded~\cite{zhou2024mixstyle}. We observe that image-level statistics vary little across slices acquired under standardized protocols. Therefore, SCB collects statistics from local regions, which exhibit substantially richer style variations and provide diverse candidate styles for subsequent intervention.
Second, FSI adaptively aggregates multiple style entries from the SCB into a composite intervention style and applies it to the support and query features while preserving anatomy-related information. In this way, FSI approximates style marginalization through efficient feature-level perturbations, exposing the model to diverse appearance variations and reducing its reliance on domain-specific style cues.
Finally, CRA strengthens the style intervention by enforcing consistency between the original and style-intervened branches at both the prototype and prediction levels. It aligns same-class prototypes with shared anchors, separates prototypes from different classes, and imposes prediction consistency to suppress style-induced variations. 
Together, SCB, FSI, and CRA approximate the style marginalization implied by backdoor adjustment, promoting deconfounded predictions that are driven primarily by anatomical evidence.
Our contributions are summarized as follows:
\begin{itemize}
	\item We formulate CD-FSMIS from a causal intervention perspective and
propose SCI, a framework that treats domain-specific
styles as confounders and approximates backdoor adjustment to mitigate their spurious effects on segmentation predictions.
	
	\item We design three complementary modules: SCB, which approximates the latent style-confounder distribution with a dynamic style bank; FSI, which performs content-preserving feature-level style interventions using SCB; and CRA, which enhances intervention invariance through prototype- and prediction-level consistency.
	
	\item Extensive experiments on multiple CD-FSMIS benchmarks demonstrate that SCI achieves superior performance.
\end{itemize}

\section{Related Work}
\noindent\textbf{Cross-Domain Few-Shot Medical Image Segmentation}. Few-shot medical image segmentation (FSMIS)~\cite{roy2020squeeze,wu2022dual,sun2022few,fan2025spenet,zhu2023few,ding2023few,tang2025few,ouyang2020self,shen2023q,cheng2025few} aims to segment unseen medical categories with only a limited number of annotated samples. CD-FSMIS extends FSMIS to unseen domains, where both category distributions and imaging styles differ from those in the source domain. Existing CD-FSMIS methods mainly follow two directions: approaches based on domain-robust feature transformations~\cite{bo2025famnet,bo2025contrastive} and complex feature matching~\cite{zhu2025robustemd,zhu2025cross}. FAMNet~\cite{bo2025famnet} applies the Fast Fourier Transform to map features into the frequency domain, from which domain-robust mid-frequency components are extracted for subsequent prediction. Conversely, matching-based frameworks like DSM~\cite{zhu2025cross} employ cross-attention mechanisms to facilitate comprehensive interactions between support and query features. Despite their remarkable progress, existing methods primarily model statistical correlations between input features and segmentation predictions, without explicitly distinguishing anatomy-related causal cues from spurious correlations induced by domain-specific styles.

\noindent\textbf{Causal Intervention}. Causal intervention techniques~\cite{neuberg2003causality,spirtes2000causation,pearl2009causality} provide a principled framework for moving beyond statistical correlations by enabling counterfactual reasoning. Style bias is commonly regarded as a confounding factor that simultaneously affects image observations and prediction outcomes, encouraging models to rely on superficial appearance cues rather than semantic content~\cite{li2026causal,li2026prototype}. As a fundamental tool in causal inference, backdoor adjustment~\cite{pearl2009causality} estimates interventional effects by marginalizing over the confounder distribution, thereby eliminating non-causal influences on predictions. In this paper, we revisit CD-FSMIS from a causal perspective by treating domain-specific styles as confounding factors and suppressing their non-causal influence on segmentation predictions through backdoor style interventions, thereby encouraging the model to learn anatomy-driven causal representations.

\section{Method}

\begin{figure}[ht]
	\centering
	\includegraphics[width=0.9\linewidth]{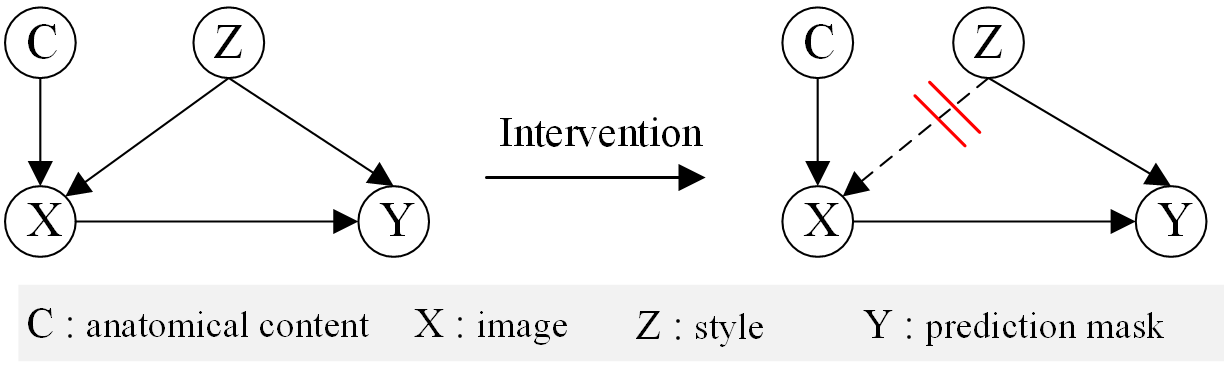}
	\caption{SCM for CD-FSMIS. The backdoor path $X\leftarrow Z\rightarrow Y$ induced by domain style is blocked by SCI, enabling the model to learn anatomy-driven representations.} 
	\label{fig:SCM}
\end{figure}

\subsection{Task Definition}
CD-FSMIS is trained on a single source domain and aims to segment novel anatomical structures in multiple unseen target domains using only limited annotated samples. Let the source domain be denoted as $D_s=\{X_s,Y_s\}$ and the target domains as $\{D_t^k=\{X_t^k,Y_t^k\}\}_{k=1}^{K}$, where $p(X_s)\neq p(X_t^k)$ indicates that the source domain and the $k$-th target domain follow different image distributions. The anatomical categories in the source and target domains are disjoint. Following prior work~\cite{zhu2025robustemd,bo2025famnet}, we adopt the 1-way-1-shot episodic setting. Each episode contains a support set $S=\{(I_s,M_s)\}$ and a query set $Q=\{(I_q,M_q)\}$, where $I_*$ and $M_*$ denote an image and its corresponding segmentation mask, respectively. During training, episodes are sampled from $D_s$, and the model learns to predict the query mask $M_q$ conditioned on the support-query pair and the support mask. During testing, the trained model is directly evaluated on episodes sampled from each unseen target domain $D_t^k$, without any additional model updating.

\subsection{Causal Intervention}

CD-FSMIS aims to generalize from limited source-domain episodes to novel anatomical categories in unseen domains. From a causal perspective, the key challenge lies in the entanglement between anatomical content and domain-specific styles in support-query pairs. This entanglement encourages the model to exploit non-causal style cues, such as intensity distributions and texture patterns, which become unreliable under domain shifts.

As illustrated in Fig.~\ref{fig:SCM}, we formulate this problem using a structural causal model (SCM). Let $C$ denote anatomical content, $Z$ denote domain style, $X$ denote the support-query image pair, and $Y$ denote the segmentation mask. The causal paths are as follows:

$C\rightarrow X\rightarrow Y$: Anatomical content determines the structural and semantic information encoded in medical images, which serves as the primary evidence for segmentation prediction. 


$X\leftarrow Z\rightarrow Y$: This backdoor path connects $X$ and $Y$ through the style confounder $Z$. Under limited source-domain observations, $Z$ tends to become spuriously associated with $Y$, encouraging the model to exploit style-related cues as shortcuts. Such style-induced shortcut learning should be blocked to promote anatomy-driven segmentation.

To suppress this shortcut, we seek the style-deconfounded prediction $P(Y\mid \operatorname{do}(X))$ instead of the observational prediction $P(Y\mid X)$. We realize the intervention at the feature level by varying the style component of $X$ while preserving its anatomical content. In this way, the causal information associated with $C$ is retained, whereas the influence of $Z$ is marginalized. According to the backdoor adjustment principle,
\begin{equation}
	P\left(Y\mid \operatorname{do}(X)\right)
	=
	\sum_{z\in\mathcal{Z}}
	P(Y\mid (X,z))P(z),
	\label{eq:backdoor}
\end{equation}
where $\mathcal{Z}$ denotes the style-confounder space and $P(z)$ denotes its distribution. Marginalizing predictions over diverse style confounders reduces style-dependent correlations and encourages anatomy-driven segmentation.

\begin{figure*}[ht]
	\centering
	\includegraphics[width=1\textwidth]{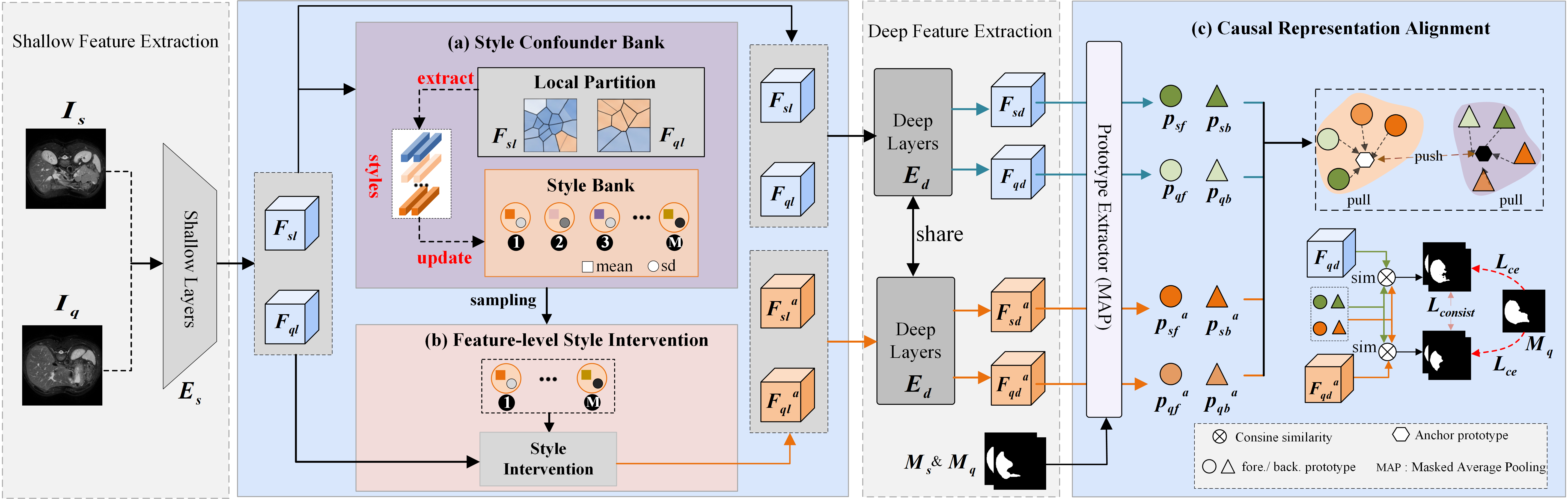}
	\caption{Overview of the proposed SCI. The SCB module constructs a style bank from local shallow-layer statistics. The FSI module performs feature-level backdoor interventions on shallow features using sampled style confounders. The CRA module aligns prototypes and predictions across original and intervened paths, encouraging the model to capture causal anatomical semantics rather than style-biased correlations.} 
	\label{fig:architecture}
\end{figure*}

\subsection{Overall Architecture}
As shown in Fig.~\ref{fig:architecture}, SCI consists of three main components:
(\textit{i}) a Style Confounder Bank (SCB) module,
(\textit{ii}) a Feature-level Style Intervention (FSI) module, and
(\textit{iii}) a Causal Representation Alignment (CRA) module.
Given a support image $I_s$ and a query image $I_q$, a shallow encoder $E_s$ first extracts their shallow features, denoted as $F_{sl}=E_s(I_s)$ and $F_{ql}=E_s(I_q)$.
These features are fed into SCB to estimate the latent distribution of domain-specific style confounders.
Based on the stored style patterns, FSI samples multiple styles and adaptively integrates them into a holistic intervention style, which is then applied to the support and query features via AdaIN~\cite{huang2017arbitrary} to obtain the style-intervened features $F_{sl}^a$ and $F_{ql}^a$. The original and style-intervened shallow features are subsequently processed by the shared deep encoder $E_d$, producing
$F_{sd}=E_d(F_{sl})$, $F_{qd}=E_d(F_{ql})$,
$F_{sd}^a=E_d(F_{sl}^a)$, and $F_{qd}^a=E_d(F_{ql}^a)$.
The resulting deep features are used for support-query similarity matching to generate segmentation predictions.
CRA further aligns the original and style-intervened branches at both prototype and prediction levels, reducing style-induced representation variations and promoting style-robust segmentation.
Through this progressive pipeline, SCI approximates the latent style-confounder distribution, performs feature-level style interventions, and aligns the intervention effects to achieve causal style deconfounding for CD-FSMIS.

\begin{figure}[ht]
	\centering
	\includegraphics[width=0.46\textwidth]{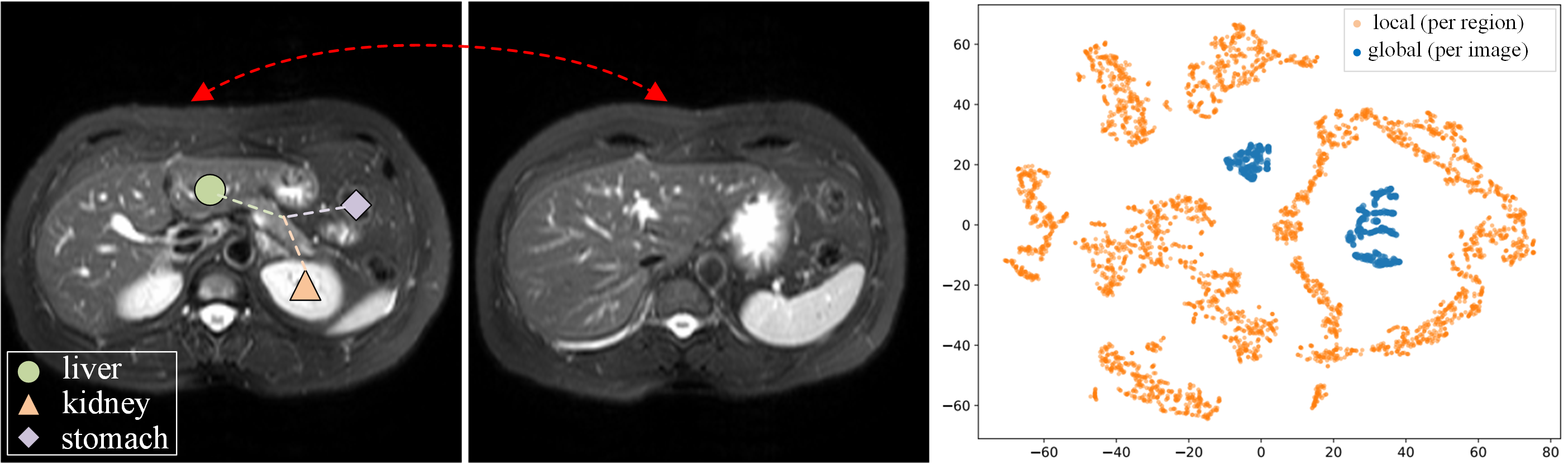}
	\caption{t-SNE visualization of global and local style distributions in the training dataset.}
	\label{fig:local_global}
\end{figure}

\subsection{Style Confounder Bank (SCB)}
\label{subsec:SCB}
Since the confounder Z in Eq.~\ref{eq:backdoor} is unobservable, we introduce SCB as its style-based proxy. Image style can be characterized by the channel-wise means and standard deviations of shallow features~\cite{zhou2024mixstyle}, which capture low-level properties such as intensity, contrast, and texture. However, global statistics offer limited diversity in medical images because standardized acquisition induces strong cross-slice appearance consistency, as indicated by the red dashed bidirectional arrows in Fig.~\ref{fig:local_global}. In contrast, local regions exhibit greater style heterogeneity. We therefore collect statistics from multiple local regions to better approximate the latent style-confounder distribution.

\noindent\textbf{Style Bank Construction.} 
We construct a learnable style bank $\mathcal{B}=\{s_i\}_{i=1}^{M}$ consisting of $M$ entries, where
$s_i=(\mu_i,\sigma_i)$ and each entry represents a distinct style
stratum. The channel dimension of each bank entry is set to $C_l$,
consistent with that of the shallow features. Specifically,
$\mu_i,\sigma_i\in\mathbb{R}^{C_l}$ are initialized element-wise as
$\mu_i\sim\mathcal{N}(0,\epsilon^2)$ and
$\sigma_i\sim\mathcal{N}(1,\epsilon^2)$, where $\epsilon$ is a small
positive constant. By treating the bank entries as discrete proxies for the latent style confounder, we approximate the backdoor adjustment in Eq.~\ref{eq:backdoor} as
\begin{equation}
	\sum_{z\in\mathcal{Z}} P(Y\mid (X,z))P(z)
	\approx
	\sum_{s\in\mathcal{B}} P(Y\mid (X,s))P(s).
	\label{eq:eq2}
\end{equation}

To extract spatially diverse local styles, we employ the Felzenszwalb graph-based segmentation algorithm~\cite{felzenszwalb2004efficient} to generate superpixel labels offline. Given the shallow support and query
features $F_{sl},F_{ql}\in\mathbb{R}^{C_l\times H_l\times W_l}$,
we resize their corresponding superpixel label maps to the feature
resolution using nearest-neighbor interpolation and randomly sample $M/2$
superpixel regions from each feature map, denoted as
$\{F_{sl}^{i}\}_{i=1}^{M/2}=\operatorname{Sample}(F_{sl},L_s)$ and
$\{F_{ql}^{j}\}_{j=1}^{M/2}=\operatorname{Sample}(F_{ql},L_q)$,
where $L_s$ and $L_q$ denote the support and query superpixel label
maps, respectively. When the number of valid regions is smaller than
$M/2$, regions are sampled with replacement. We then combine the
sampled support and query regions into a unified local candidate set:
\begin{equation}
	\mathcal{F}_{\mathrm{loc}}
	=
	\{F_{sl}^{i}\}_{i=1}^{M/2}
	\cup
	\{F_{ql}^{j}\}_{j=1}^{M/2}
	=
	\{F^{k}\}_{k=1}^{M}.
	\label{eq:local_candidate_set}
\end{equation}

For each candidate region $F^{k}\in\mathcal{F}_{\mathrm{loc}}$, its channel-wise statistics are computed as:
\begin{equation}
	\begin{aligned}
		\mu^{k}
		&=
		\frac{1}{N_k}
		\sum_{(h,w)\in\mathcal{R}_k}
		F^{k}_{:,h,w},\\
		\sigma^{k}
		&=
		\sqrt{
			\frac{1}{N_k}
			\sum_{(h,w)\in\mathcal{R}_k}
			\left(F^{k}_{:,h,w}-\mu^{k}\right)^2 + \epsilon
		},
	\end{aligned}
	\label{eq:local_statistics}
\end{equation}
where $\mathcal{R}_k$ denotes the set of spatial locations belonging to the $k$-th local region, and $N_k=|\mathcal{R}_k|$ denotes the number of spatial positions within that region.

Given the style descriptors of the $i$-th bank entry and the
$k$-th local candidate, denoted as $\tilde{v}_i=[\operatorname{norm}(\mu_i); \operatorname{norm}(\sigma_i)]$ and $\tilde{v}^{k}=[\operatorname{norm}(\mu^{k});\operatorname{norm}(\sigma^{k})]$, respectively, where $\operatorname{norm}(\cdot)$ denotes L2 normalization, we compute their pairwise cosine similarities and perform greedy
one-to-one matching. At each step, the most similar bank-candidate
pair is selected, and the matched entry and candidate are no longer
considered. Let $\pi(i)$ denote the local
candidate matched to the $i$-th bank entry. In addition to gradient-based optimization, the matched bank entries are refined via exponential moving average:
\begin{equation}
	\begin{aligned}
		\mu_i
		&\leftarrow
		(1-\eta)\mu_i+\eta\mu^{\pi(i)},\\
		\sigma_i
		&\leftarrow
		(1-\eta)\sigma_i+\eta\sigma^{\pi(i)},
	\end{aligned}
	\label{eq:bank_update}
\end{equation}
where $\eta=0.15$ denotes the update magnitude. 

To ensure sufficient style diversity, we introduce a diversity loss that penalizes the pairwise similarity between bank entries: 
\begin{equation}
	\mathcal{L}_{\mathrm{div}}
	=
	\frac{1}{M(M-1)}
	\sum_{i=1}^{M}
	\sum_{\substack{j\neq i}}^{M}
	(
	\frac{
		\tilde{v}_i^{\top}\tilde{v}_j
	}{
		\|\tilde{v}_i\|_2\|\tilde{v}_j\|_2
	})^2.
	\label{eq:diversity_loss}
\end{equation}
By encouraging different bank entries to cover distinct style strata, SCB provides a finite empirical approximation of the latent style-confounder distribution required for subsequent intervention. 

\subsection{Feature-level Style Intervention (FSI)}
\label{subsec:FSI}
Given the style bank $\mathcal{B}=\{s_i\}_{i=1}^{M}$ learned by SCB, FSI performs style intervention on the shallow support and query features. Concretely, FSI assigns an episode-adaptive weight to each bank entry, fuses the weighted entries into a single holistic style, and transfers this style to $F_{sl}$ and $F_{ql}$ via AdaIN~\cite{huang2017arbitrary}. To make Eq.~\ref{eq:eq2} tractable, we adopt the Normalized Weighted Geometric Mean (NWGM)~\cite{xu2015show} approximation:
\begin{equation}
	\begin{aligned}
		\sum_{s\in\mathcal{B}}P\big(Y\mid (X,s)\big)P(s)
		&=
		\sum_{i=1}^{M}P\big(Y\mid (X,s_i)\big)P(s_i)\\
		&\overset{\text{NWGM}}{\approx}
		P\Big(Y\ \Big|\ \sum_{i=1}^{M} (X,s_i)\,P(s_i)\Big),
	\end{aligned}
	\label{eq:fsi_approximation1223}
\end{equation}
in this way a single forward pass on an aggregated input replaces the $M$-way mixture of predictions.

We instantiate the pair $(X,s)$, i.e., content $X$ carrying style $s$, by AdaIN, and replace the stratum prior $P(s_i)$ with an episode-adaptive importance weight $w_i$ defined in Eq.~\ref{eq:style_weight}. Because a bank entry is a pair of first- and second-order statistics, AdaIN acts as a channel-wise affine map of the normalized content $\widehat{X}=(X-\mu(X))/(\sigma(X)+\epsilon)$, and the aggregation therefore admits a closed form:
\begin{equation}
	\begin{aligned}
		\sum_{i=1}^{M} (X,s_i)\,P(s_i)
		&=
		\sum_{i=1}^{M} w_i\operatorname{AdaIN}(X,s_i)\\
		&=
		\sum_{i=1}^{M} w_i\left(\sigma_i\widehat{X}+\mu_i\right)\\
		&=
		\Big(\sum_{i=1}^{M}w_i\sigma_i\Big)\widehat{X}
		+
		\sum_{i=1}^{M}w_i\mu_i\\
		&=
		\tilde{\sigma}\widehat{X}+\tilde{\mu}
		=
		\operatorname{AdaIN}(X,\tilde{s}).
	\end{aligned}
	\label{eq:adain_fusion_equivalence}
\end{equation}
Combining Eqs.~\ref{eq:backdoor}, \ref{eq:eq2}, \ref{eq:fsi_approximation1223} and \ref{eq:adain_fusion_equivalence}, we obtain
\begin{equation}
	P(Y\mid \mathrm{do}(X))
	\;\approx\;
	P\big(Y\mid \operatorname{AdaIN}(X,\tilde{s})\big),
	\label{eq:fsi_final}
\end{equation}
where $\tilde{s}=\big(\textstyle\sum_{i=1}^{M}w_i\mu_i;\ \sum_{i=1}^{M}w_i\sigma_i\big)$ denotes the holistic style obtained by adaptively fusing multiple styles. In this way, the backdoor adjustment over the style confounder collapses into a single AdaIN with a dynamically fused holistic style, reducing $M$ forward passes to one.

As for $w_i$, we adopt negative-cosine weighting to make the intervention informative, which assigns lower weights to styles similar to the current episode and prioritizes distinct ones. Given the support and query shallow features $F_{sl}$ and $F_{ql}$, we define their averaged style descriptor as $v_x=\tfrac{1}{2}\big([\operatorname{norm}(\mu(F_{sl}));\operatorname{norm}(\sigma(F_{sl}))]+[\operatorname{norm}(\mu(F_{ql}));\operatorname{norm}(\sigma(F_{ql}))]\big)$, and denote by $v_i=[\operatorname{norm}(\mu_i);\operatorname{norm}(\sigma_i)]$ the style descriptor of the $i$-th entry in the style bank. The importance weight is then obtained as 
\begin{equation}
	w_i=
	\frac{
		\exp\left(-\cos(v_x,v_i)/\tau\right)
	}{
		\sum_{j=1}^{M}\exp\left(-\cos(v_x,v_j)/\tau\right)
	},
	\label{eq:style_weight}
\end{equation}
where $\tau$ is the temperature coefficient, empirically set to 0.5.

Finally, the style-intervened support and query features are obtained as
$F_{sl}^{a}=\operatorname{AdaIN}(F_{sl},\tilde{s})$ and
$F_{ql}^{a}=\operatorname{AdaIN}(F_{ql},\tilde{s})$,
respectively.

\subsection{Causal Representation Alignment (CRA)}
\label{subsec:CRA}
We propose the CRA module to explicitly enforce the intervention invariance implied by the backdoor adjustment. When predictions are invariant across the original and intervened styles, marginalizing over the style-confounder distribution effectively yields a style-independent, anatomy-driven prediction. CRA imposes this invariance at both the prototype and prediction levels. After FSI, the shallow features of both branches are forwarded through the deep encoder $E_d$, yielding $F_{sd}=E_d(F_{sl})$ and $F_{qd}=E_d(F_{ql})$ for the original branch, and $F_{sd}^{a}=E_d(F_{sl}^{a})$ and $F_{qd}^{a}=E_d(F_{ql}^{a})$ for the intervened one. For notational convenience, we collect the four deep-layer features into a set $\mathcal{F}=\{F_{sd}, F_{qd}, F_{sd}^{a}, F_{qd}^{a}\}$.

\noindent\textbf{Prototype-level Alignment.} We compute foreground ($f$) and background ($b$) prototypes by masked average pooling (MAP)~\cite{zhang2020sg}. Given a feature map $F\in\mathcal{F}$ with $F\in\mathbb{R}^{C_d\times H_d\times W_d}$, the prototype of class $c\in\{f,b\}$ is computed as:
\begin{equation}
	p_{c}(F)
	=
	\frac{
		\sum_{h,w}F_{:,h,w}\cdot R(M_c(h,w))
	}{
		\sum_{h,w}R(M_c(h,w))+\epsilon
	},
\end{equation}
where $M_c(h,w)$ denotes the mask value of class $c$ at spatial location $(h,w)$, with $c\in\{f,b\}$ representing foreground and background, respectively, and $R(\cdot)$ resizes the corresponding support or query mask to the feature resolution.

Prototype-level alignment is enforced by $\mathcal{L}_{\mathrm{proto}}$, which encourages prototypes from the same semantic class across the original and style-intervened branches to approach a shared class anchor, while enforcing foreground-background anchor separation in the embedding space:
\begin{equation}
	\begin{aligned}
		\mathcal{L}_{proto}
		={}&
		\sum_{c\in\{f,b\}}
		\sum_{F\in\mathcal{F}}
		\|p_c(F)-p_c^*\|_2^2
		\\
		&+
		\max(0,\cos(p_f^*,p_b^*)-\alpha),
	\end{aligned}
	\label{eq:proto_loss}
\end{equation}
where the first and second terms denote the intra-class alignment ($\mathcal{L}_{pull}$) and inter-class separation ($\mathcal{L}_{push}$) losses, respectively. $p_c^{*}=\tfrac{1}{|\mathcal{F}|}\textstyle\sum_{F\in\mathcal{F}}p_c(F)$ is the anchor prototype of class $c$, $\cos(\cdot,\cdot)$ is the cosine similarity, and $\alpha=0.5$ is the separation margin.

\noindent\textbf{Prediction-level Alignment.} We perform support-query similarity matching across the original and style-intervened branches. Specifically, for a query feature $F_q\in\{F_{qd}, F_{qd}^{a}\}$ and support prototypes derived from $F_s\in\{F_{sd}, F_{sd}^{a}\}$, the per-pixel segmentation prediction is computed as:
\begin{equation}
	\hat{M}(F_q,F_s)
	=
	\mathrm{softmax}\!\left(
	\begin{bmatrix}
		\cos\!\big(F_q,\,
		p_f(F_s)\big)
		\\
		\cos\!\big(F_q,\,
		p_b(F_s)\big)
	\end{bmatrix}
	\right).
\end{equation}
Considering all query-support pairs results in four prediction maps 
$\mathcal{P}=\{\hat{M}(F_{qd},F_{sd}),\hat{M}(F_{qd},F_{sd}^{a}),
\hat{M}(F_{qd}^{a},F_{sd}), \\ \hat{M}(F_{qd}^{a},F_{sd}^{a})\}$.
These maps represent different matching paths between the original and style-intervened branches. The prediction consistency loss is defined as:
\begin{equation}
	\mathcal{L}_{consist}
	=
	\frac{2}{|\mathcal{P}|(|\mathcal{P}|-1)}
	\sum_{\substack{\hat{M}_i,\hat{M}_j\in\mathcal{P}\\ i< j}}
	\|\hat{M}_i-\hat{M}_j\|_2^2 .
	\label{eq:pred_loss}
\end{equation}

The cross-entropy loss is applied to all prediction paths:
\begin{equation}
	\mathcal{L}_{ce}
	=
	\frac{1}{|\mathcal{P}|}
	\sum_{\hat{M}\in\mathcal{P}}
	\mathrm{CE}(\hat{M},M_q).
\end{equation}

\section{Experiments}

\begin{table*}[t]
	\renewcommand{\arraystretch}{1.1}
	\resizebox{\textwidth}{!}{
		\begin{tabular}{lcccccccc}
			\toprule
			\multirow{2}{*}{Method} & \multirow{2}{*}{Ref.} 
			& \multicolumn{4}{c}{MI-PMR} & ISIC2018 & Chest X-Ray \\
			\cmidrule(lr){3-6} \cmidrule(lr){7-7} \cmidrule(lr){8-8}
			& & Bladder & CG & Rectum & \textbf{Mean} & Lesions & Lung \\
			\midrule
			
			GMRD~\cite{cheng2024few} & TMI'24 
			& 53.26$\pm$2.84 & 45.38$\pm$1.47 & 44.05$\pm$2.39 & 47.56$\pm$1.08
			& 39.86$\pm$4.37 & 45.12$\pm$1.29 \\
			
			IFA~\cite{nie2024cross} & CVPR'24 
			& 58.06$\pm$2.39 & 44.72$\pm$4.08 & 45.82$\pm$3.47 & 49.53$\pm$1.96
			& 49.04$\pm$4.51 & 63.51$\pm$1.73 \\
			
			DRA~\cite{su2024domain} & CVPR'24 
			& 56.83$\pm$2.86 & 42.07$\pm$3.05 & 43.17$\pm$1.36 & 47.36$\pm$3.35
			& 44.63$\pm$2.03 & 57.92$\pm$4.02 \\
			
			ABCDFSS~\cite{herzog2024adapt} & CVPR'24
			& 61.09$\pm$4.28 & 45.22$\pm$3.74 & 41.73$\pm$0.57 & 49.35$\pm$1.83
			& 45.23$\pm$4.38 & 60.22$\pm$2.84 \\
			
			FAMNet~\cite{bo2025famnet} & AAAI'25
			& \underline{62.71$\pm$2.05} & 32.81$\pm$4.38 & 43.04$\pm$3.09 & 46.19$\pm$2.76
			& 41.72$\pm$3.86 & 68.26$\pm$3.49 \\
			
			DSM~\cite{zhu2025cross} & TIP'25
			& 59.71$\pm$4.97 & \underline{45.66$\pm$3.48} & \textbf{49.25$\pm$0.33} & \underline{51.54$\pm$2.39}
			& 51.95$\pm$3.38 & 78.64$\pm$3.05 \\
			
			DCDNet~\cite{cong2026divide} & AAAI'26
			& 51.26$\pm$2.37 & 44.77$\pm$2.15 & 36.91$\pm$2.55 & 44.31$\pm$2.09
			& 53.44$\pm$1.82 & 79.20$\pm$1.64 \\
			
			MPA~\cite{nie2026cross} & CVPR'26
			& 55.06$\pm$4.01 & 42.39$\pm$2.59 & 40.51$\pm$3.18 & 45.98$\pm$2.74
			& \underline{54.19$\pm$1.17} & \underline{81.34$\pm$1.52} \\
			
			\rowcolor[gray]{0.9}
			\textbf{SCI (ours)} & -
			& \textbf{64.89$\pm$1.92} & \textbf{50.61$\pm$1.01} & \underline{46.67$\pm$1.47} & \textbf{54.05$\pm$1.38}
			& \textbf{56.21$\pm$1.43} & \textbf{85.70$\pm$2.36} \\
			
			\bottomrule
		\end{tabular}
		
	}
		\caption{Segmentation results in DSC (\%). The \textbf{best} value is shown in bold font, and the \underline{second-best} value is underlined.}
	\label{tab:medical_results}
\end{table*}

\subsection{Experiment Setup}
\textbf{Datasets and Evaluation Metric.}
Following the setting in DSM~\cite{zhu2025cross}, we use AMOS-CT~\cite{ji2022amos} as the source domain for training and evaluate the trained model on three target-domain datasets: ISIC2018~\cite{tschandl2018ham10000}, Chest X-Ray~\cite{jaeger2013automatic,candemir2013lung}, and MI-PMR~\cite{li2023prototypical}. These datasets differ substantially in imaging modality (CT, dermoscopy, X-ray, and MRI), anatomical focus, and visual appearance, providing a challenging benchmark for assessing cross-domain generalization. Following common practice in CD-FSMIS, we adopt the Dice Similarity Coefficient (DSC) as the evaluation metric. DSC quantifies the overlap between the predicted segmentation and the ground-truth mask, and is defined as $\mathrm{DSC}=\frac{2|P\cap G|}{|P|+|G|}\times100\%$, where $P$ and $G$ denote the predicted and ground-truth regions, respectively.

\textbf{Implementation Details.} Following previous works, we adopt a ResNet-101~\cite{he2016deep} backbone pre-trained on MS-COCO~\cite{lin2014microsoft} for fair comparison. As shown in Fig.~\ref{fig:architecture}, Stage 0 and Stages 1-3 serve as the shallow and deep feature extractors, respectively. For a unified 2D pipeline, AMOS-CT and MI-PMR volumes are converted into axial slices, while Chest X-ray and ISIC2018 images are used directly. All images and masks are resized to $256\times256$, and image intensities are normalized to $[0,1]$. The model is optimized using SGD with an initial learning rate of $1\times10^{-3}$, a momentum of 0.9, and a weight decay of $5\times10^{-4}$. Training is conducted for 30,000 iterations with a batch size of 1. \textbf{The ground-truth query mask is used only during training. During inference, only the style-intervention branch is retained, which performs standard support-query matching without requiring query masks.} All experiments are conducted using PyTorch on a single NVIDIA RTX 4090 GPU with Ubuntu 22.04, Python 3.8.19, and CUDA 11.8.

\subsection{Comparison with State-of-the-Art Methods}

\begin{figure}[t]
	\centering
	\includegraphics[width=0.45\textwidth]{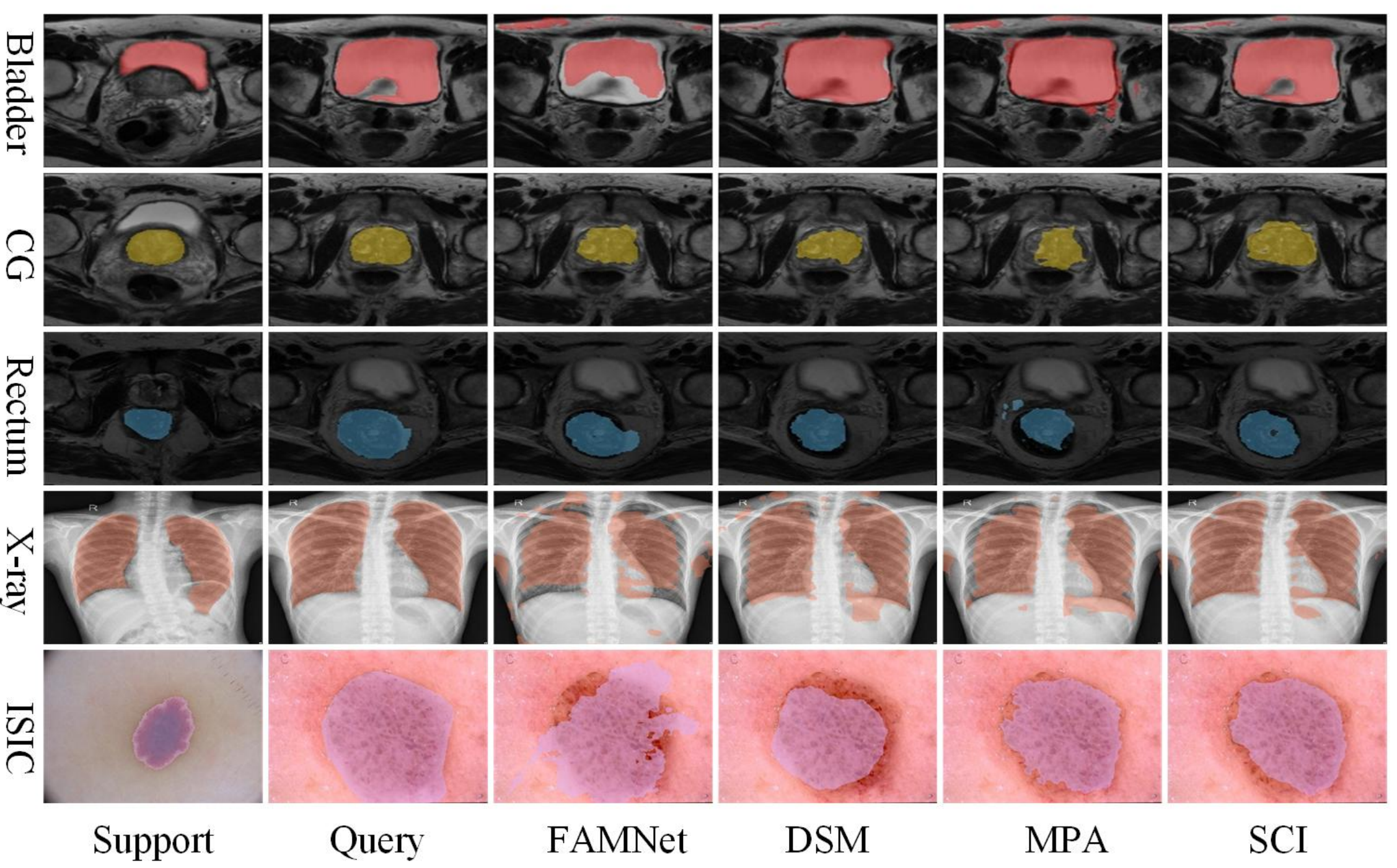}
	\caption{From left to right: support image with mask, query image with GT, and predictions from FAMNet, DSM, MPA, and our SCI.}
	\label{fig:vis_fig}
\end{figure}

\begin{figure}[ht]
	\centering
	\includegraphics[width=0.43\textwidth]{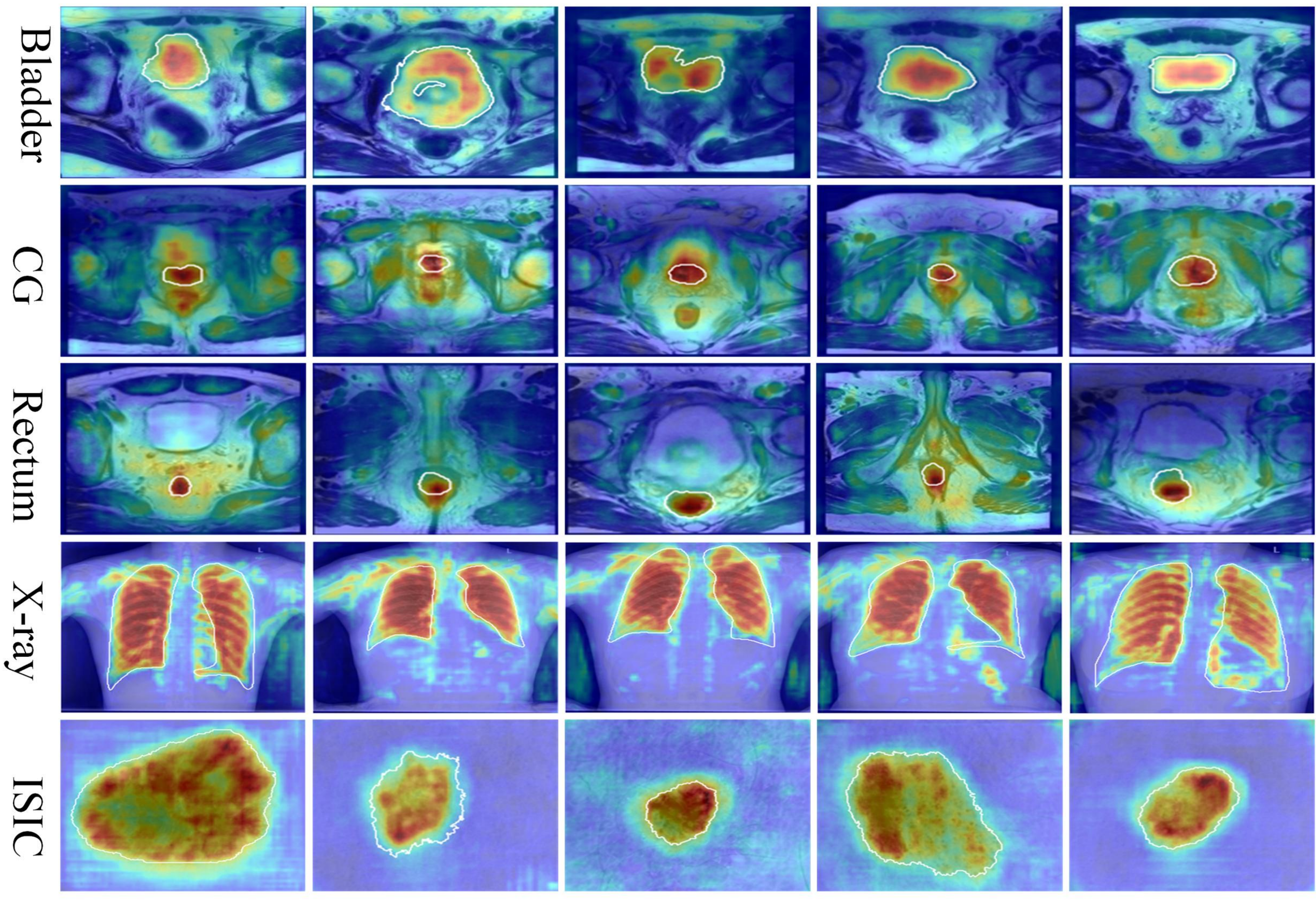}
	\caption{Grad-CAM of SCI on target-domain datasets.}
	\label{fig:gradcam}
\end{figure}

\textbf{Quantitative and Qualitative Comparisons.} As shown in Tab.~\ref{tab:medical_results}, our proposed SCI achieves superior performance across three target-domain datasets. Specifically, on the MI-PMR dataset, SCI achieves the highest mean DSC of 54.05\%, surpassing the previous state-of-the-art method DSM (51.54\%) by 2.51\%. Similarly, SCI obtains the highest DSC scores on the ISIC2018 and Chest X-Ray datasets, achieving 56.21\% and 85.70\%, respectively. Compared with MPA, SCI improves the DSC by 2.02\% and 4.36\% on these two datasets, respectively. We also present qualitative comparisons in Fig.~\ref{fig:vis_fig}. SCI produces more complete foreground regions and fewer style-induced false responses under target-domain appearance variations, suggesting that the learned representations are less sensitive to source-specific texture or contrast variations. Furthermore, we visualize the activation maps of SCI using Grad-CAM~\cite{selvaraju2017grad} on these target-domain datasets, as shown in Fig.~\ref{fig:gradcam}. The results show that SCI focuses on target anatomical regions and captures relevant semantic features.

\subsection{Ablation Study}
\subsubsection{Effectiveness of key Modules.} We conduct module ablation studies on MI-PMR and ISIC2018 by progressively adding \textbf{SCB+FSI} and \textbf{CRA} to evaluate their contributions.
\begin{center}
	\begin{minipage}{\linewidth}
		
		\centering
		\small
		\setlength{\tabcolsep}{4pt}
		\begin{tabular}{lcccc}
			\toprule
			\textbf{Methods} & \textbf{SCB+FSI} & \textbf{CRA} & \textbf{MI-PMR} & \textbf{ISIC2018} \\
			\midrule
			Baseline      &            &            & 47.26 & 45.74 \\
			w/ SCB+FSI      & \checkmark &            & 51.07 & 54.39\\
			w/ SCB+FSI, CRA & \checkmark & \checkmark & \textbf{54.05} & \textbf{56.21} \\
			\bottomrule
		\end{tabular}
		\captionof{table}{Ablation study of key modules.}
		\label{tab:ablation}
	\end{minipage}
\end{center}
As shown in Tab.~\ref{tab:ablation}, the baseline achieves mean DSCs of 47.26\% and 45.74\% on MI-PMR and ISIC2018, respectively. Introducing \textbf{SCB+FSI} improves the performance to 51.07\% and 54.39\%, yielding gains of 3.81\% and 8.65\%, respectively. This demonstrates that style-confounder intervention effectively mitigates style-dependent shortcuts and improves cross-domain robustness. By further incorporating \textbf{CRA}, SCI achieves the best performance of 54.05\% on MI-PMR and 56.21\% on ISIC2018, with additional improvements of 2.98\% and 1.82\%, respectively. These results highlight the importance of prototype-level and prediction-level consistency alignment after style intervention.

\subsubsection{Analysis of Style Confounder Bank.}
\begin{figure}[ht]
	\centering
	\includegraphics[width=0.45\textwidth]{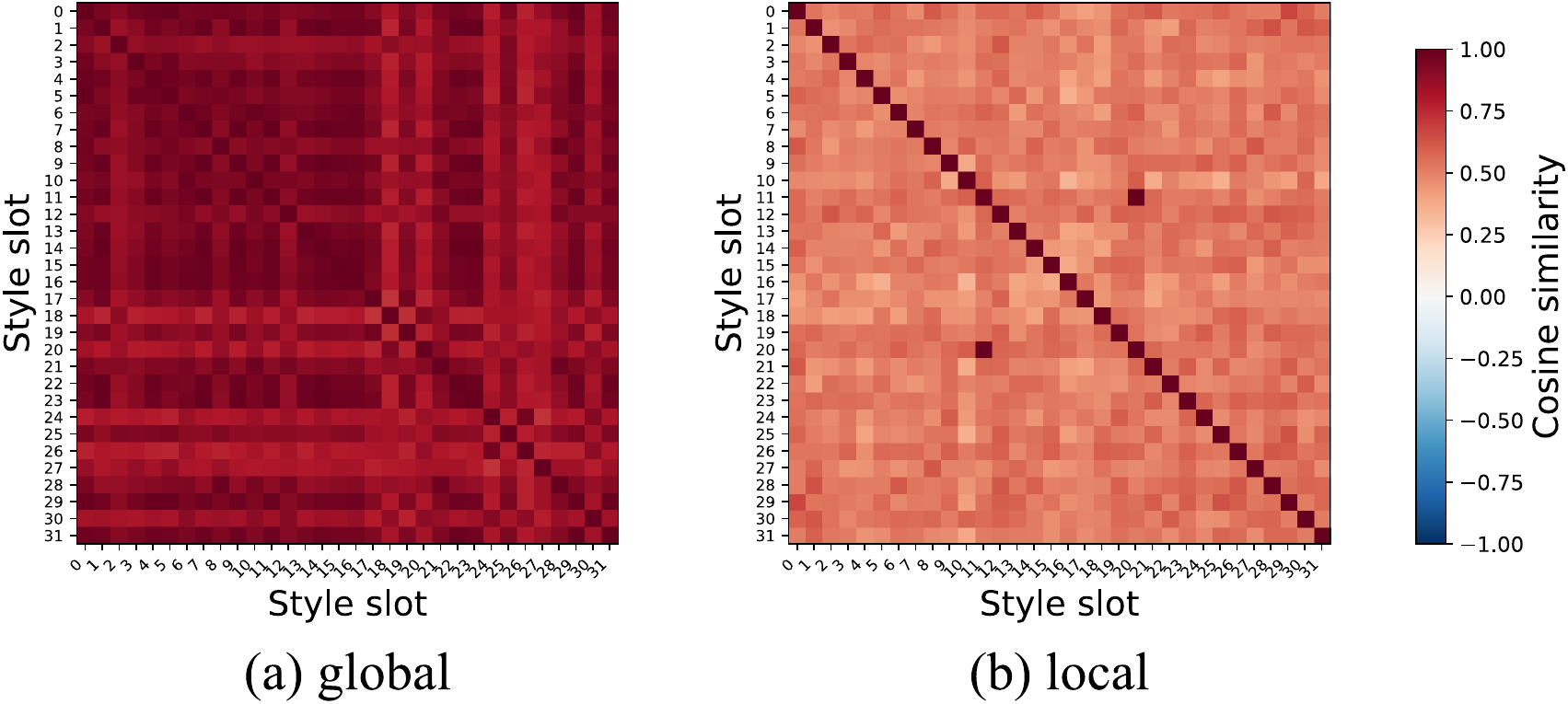}
	\caption{Similarity maps of global and local style banks. Global styles show higher inter-entry similarity, whereas local styles exhibit more diverse distributions.}
	\label{fig:style_similarity}
\end{figure}

We investigate the design choices of SCB on ISIC2018, including local style extraction, diversity constraints, and module placement.
\begin{center}
	\begin{minipage}{\linewidth}
	
		\centering
		\footnotesize
		\setlength{\tabcolsep}{5pt}
		\begin{tabular}{lcccc}
			\toprule
			\multicolumn{5}{l}{\textit{(a) Strategy and Diversity Constraint}} \\
			\midrule
			\textbf{Variant} & \textbf{Global} & \textbf{Local} &  \textbf{$\mathcal{L}_{div}$} & \textbf{DSC (\%)} \\
			\midrule
			Global w/o $\mathcal{L}_{div}$& \checkmark &  &  & 52.66 \\
			Global w $\mathcal{L}_{div}$& \checkmark &  &\checkmark  & 54.28 \\
			Local w/o $\mathcal{L}_{div}$ &  & \checkmark &  & 54.97 \\
			Local w/ $\mathcal{L}_{div}$
			&  & \checkmark & \checkmark & \textbf{56.21} \\
			\midrule
			\multicolumn{5}{l}{\textit{(b) SCB Position Ablation}} \\
			\midrule
			\textbf{Position} & \multicolumn{3}{l}{\textbf{Level}} & \textbf{DSC (\%)} \\
			\midrule
			Stage 0 & \multicolumn{3}{l}{Shallow} & \textbf{56.21} \\
			Stage 1 & \multicolumn{3}{l}{Mid-Shallow} & 54.76 \\
			Stage 2 & \multicolumn{3}{l}{Mid-Deep} & 51.82 \\
			\bottomrule
		\end{tabular}
			\captionof{table}{Ablation study of the SCB module.}
		\label{tab:sce_analysis}
	\end{minipage}
\end{center}
As shown in Tab.~\ref{tab:sce_analysis}(a), local style extraction outperforms global statistics (56.21\% vs. 54.28\%), demonstrating that local regions provide more diverse style for intervention. We further visualize the pairwise similarities among style entries in the style banks constructed by the two extraction strategies, as shown in Fig.~\ref{fig:style_similarity}. Removing $\mathcal{L}_{div}$ degrades performance, indicating that diversity regularization prevents the style bank from collapsing into limited source styles. Tab.~\ref{tab:sce_analysis}(b) shows that placing SCB at the shallowest layer achieves the best performance, consistent with the observation that early layers capture domain-specific style cues.

\subsubsection{Analysis of Causal Representation Alignment.}
To verify the effectiveness of CRA, we analyze the alignment constraints $\mathcal{L}_{pull}$ and $\mathcal{L}_{push}$ (Eq.~\ref{eq:proto_loss}) together with the prediction consistency loss $\mathcal{L}_{consist}$ (Eq.~\ref{eq:pred_loss}) on ISIC2018.
\begin{center}
	\begin{minipage}{\linewidth}
		
		\centering
		\footnotesize
		\setlength{\tabcolsep}{3pt}
		\begin{tabular}{lcccc}
			\toprule
			\textbf{Variant} & $\mathcal{L}_{pull}$ & $\mathcal{L}_{push}$ & $\mathcal{L}_{consist}$ & \textbf{DSC (\%)} \\
			\midrule
			w/o $\mathcal{L}_{pull}$ & & \checkmark & \checkmark & 55.47 \\
			w/o $\mathcal{L}_{push}$ & \checkmark & & \checkmark & 55.08 \\
			w/o $\mathcal{L}_{consist}$ & \checkmark & \checkmark & & 54.92 \\
			\midrule
			\textbf{w/ All (SCI)} & \checkmark & \checkmark & \checkmark & \textbf{56.21} \\
			\bottomrule
		\end{tabular}
		\captionof{table}{Ablation study of different alignment losses in CRA.}
		\label{tab:loss_cpa_ablation}
	\end{minipage}
\end{center}
As shown in Tab.~\ref{tab:loss_cpa_ablation}, removing any component degrades performance. The results indicate that intra-class compactness, inter-class separability, and prediction consistency jointly suppress intervention-induced variation while preserving foreground-background discrimination, thereby encouraging stable causal representations under style intervention.

\subsubsection{Parameter Sensitivity Analysis.} We conduct sensitivity analyses on three key hyperparameters on ISIC2018: the style bank size $M$, style update magnitude $\eta$, and foreground-background anchor prototype margin $\alpha$.

\begin{figure}[ht]
	\centering
	\includegraphics[width=1\linewidth]{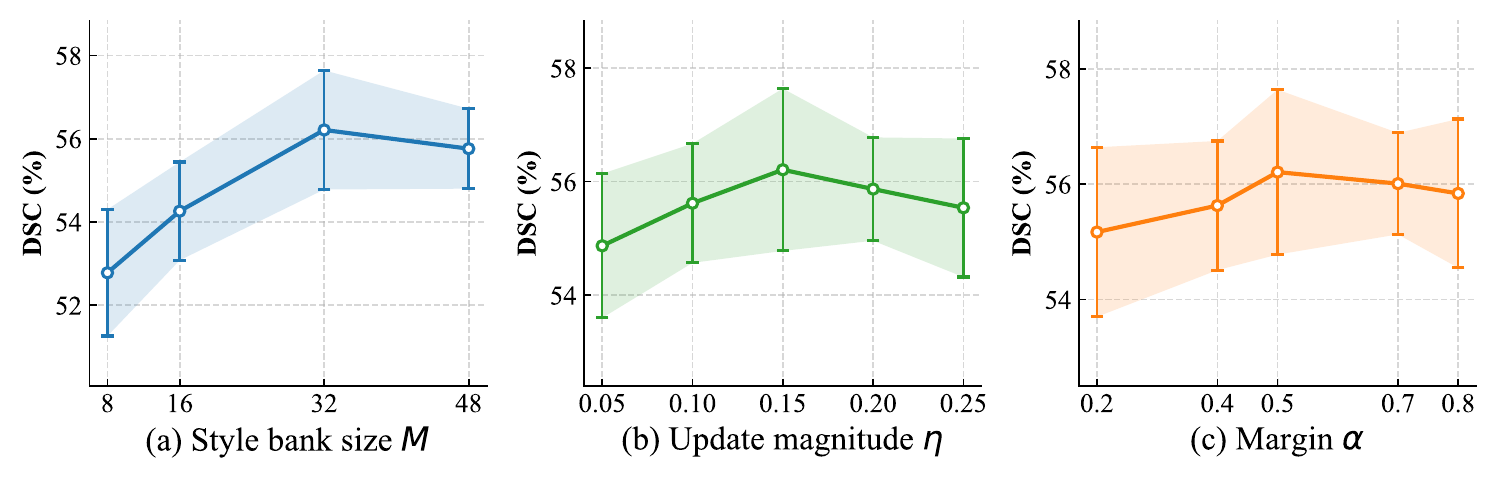}
	\caption{Sensitivity analysis of key hyperparameters in SCI.}
	\label{fig:hyper_para}
\end{figure}

As shown in Fig.~\ref{fig:hyper_para}, $M=32$ achieves the best performance. A smaller style bank provides insufficient coverage of the latent style distribution, whereas an overly large bank can learn unreliable styles under the diversity constraint. Since medical image styles are primarily determined by acquisition protocols and imaging conditions, excessive style entries introduce unrealistic variations and lead to suboptimal interventions. The optimal update magnitude is $\eta=0.15$, balancing style adaptation and diversity preservation. For the separation margin, $\alpha=0.5$ provides the best trade-off between prototype discriminability and feature invariance, while overly small or large margins limit effective alignment.

\section{Conclusion}
In this paper, we propose SCI, a novel causal framework for CD-FSMIS. By explicitly modeling domain-specific styles as confounding variables, SCI approximates backdoor adjustment through feature-level content-preserving style interventions, thereby mitigating the spurious influence of domain styles on segmentation predictions. Extensive experiments on multiple benchmarks demonstrate that SCI consistently achieves superior performance.

\FloatBarrier
\section*{Acknowledgments}
This work was supported in part by the National Key Research and Development Program of China (No. 2026YFC3410400) and the National Natural Science Foundation of China (No. 62476015).

\putbib[aaai2027]
\end{bibunit}

\MakeSCIAppendixTitle
\appendix
\begin{bibunit}
\let\cite\citep

\subsection{Datasets}
\textbf{AMOS-CT}~\cite{ji2022amos} contains 400 CT cases collected from multiple medical centers. It provides pixel-level annotations for 14 abdominal organs and anatomical structures, covering a wide range of segmentation targets. In our experiments, AMOS-CT serves as the source domain, where episodic training is performed to learn transferable segmentation representations.

\textbf{MI-PMR}~\cite{li2023prototypical} contains 403 multi-center prostate magnetic resonance imaging (MRI) scans with annotations for three anatomical structures: central gland (CG), bladder, and rectum. The scans are collected from multiple institutions, introducing diverse imaging characteristics caused by variations in acquisition protocols, scanners, and anatomical structures.

\textbf{ISIC2018}~\cite{tschandl2018ham10000} contains 2,594 dermoscopic skin images with corresponding lesion annotations for skin lesion segmentation. It exhibits diverse lesion appearances with substantial variations in morphology, including shape, texture, and boundary characteristics. Moreover, imaging artifacts such as hair occlusion, illumination changes, and low-contrast boundaries further increase visual complexity.

\textbf{Chest X-Ray}~\cite{jaeger2013automatic,candemir2013lung} contains 704 chest radiographs for tuberculosis-related image analysis. The dataset was established through a collaboration between the National Library of Medicine, Maryland, USA, and Shenzhen No. 3 People’s Hospital, Guangdong Medical College, China. It presents considerable appearance variations due to limited soft-tissue contrast and modality-specific intensity distributions.

\subsection{Local Region Partitioning in SCB}

\begin{figure}[ht]
	\centering
	\includegraphics[width=0.9\linewidth]{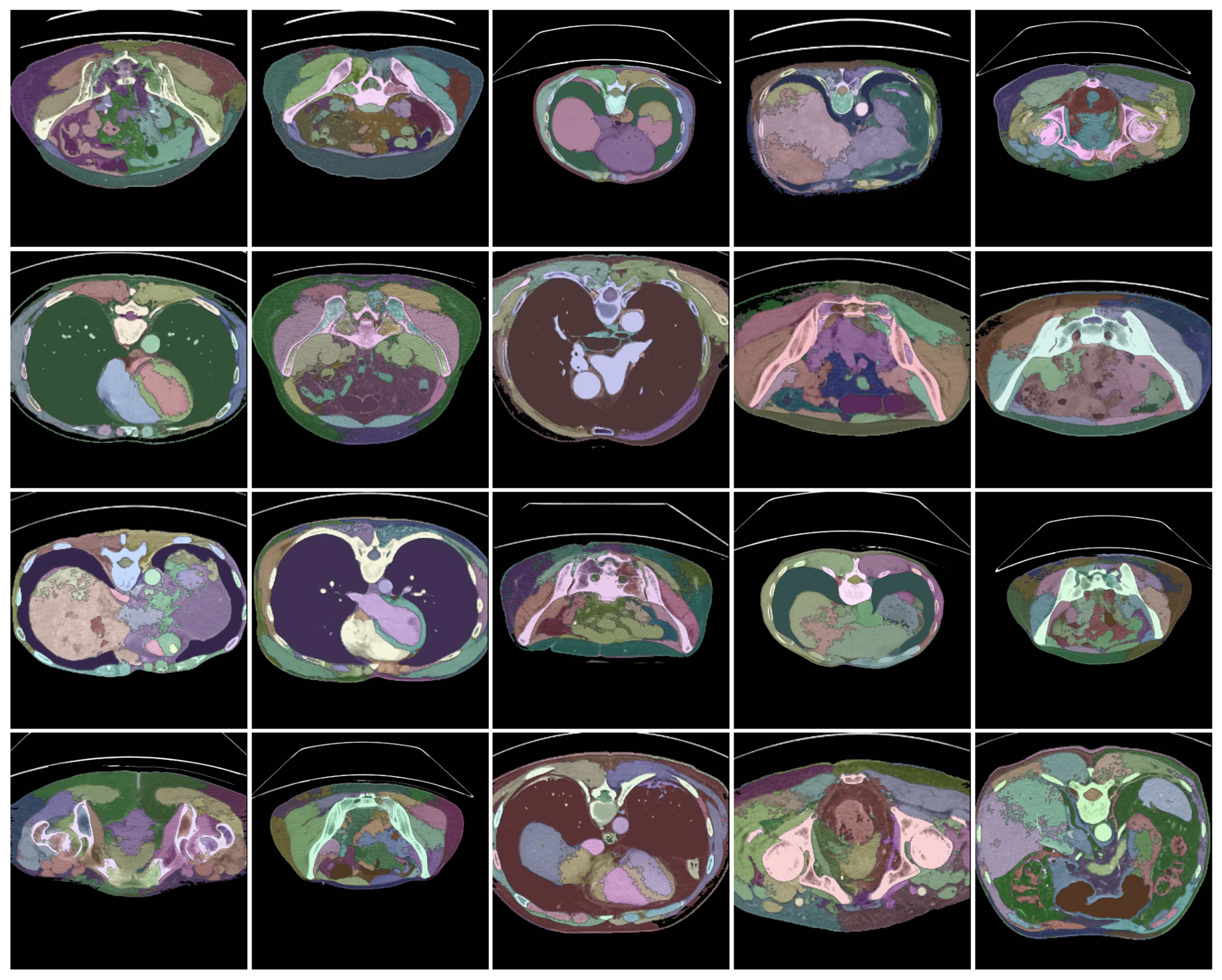}
	\caption{Visualization of superpixel-based region partitioning.}
	\label{fig:superpixel}
\end{figure}

To extract spatially diverse local styles, we employ the Felzenszwalb graph-based segmentation algorithm~\cite{felzenszwalb2004efficient} to generate superpixel labels offline. Specifically, the algorithm constructs a weighted graph by treating pixels as nodes and measuring edge weights based on local appearance differences. It then progressively merges neighboring regions according to the internal variation and inter-region dissimilarity, producing adaptive superpixel-like regions with preserved local boundaries. As shown in Fig.~\ref{fig:superpixel}, we present the local partitioning results of several training images. Compared with global image statistics, superpixel partitioning captures fine-grained regional appearance variations across tissues and anatomical structures, providing diverse style statistics to enrich the style bank and better approximate the latent style-confounder distribution. Furthermore, we conduct experiments to investigate the impact of different local partitioning strategies on model performance.

\begin{center}
	\begin{minipage}{\linewidth}
		
		\centering
		\footnotesize
		\setlength{\tabcolsep}{6pt}
		\begin{tabular}{lccc}
			\toprule
			\textbf{Variant} & \textbf{MI-PMR} & \textbf{ISIC2018} & \textbf{FPS$\uparrow$} \\
			\midrule
			Voronoi-based & 50.67 & 52.08 & 15.46 \\
			K-means& 49.22 & 50.74 & 10.68 \\
			Felzenszwalb & \textbf{54.05} & \textbf{56.21} & \textbf{18.38} \\
			\bottomrule
		\end{tabular}
		\captionof{table}{Comparison of different local region partition strategies. FPS denotes frames processed per second.}
		\label{tab:local_partition_comparison}
	\end{minipage}
\end{center}

As shown in Table~\ref{tab:local_partition_comparison}, we compare three local partition strategies, including Voronoi-based partitioning~\cite{aurenhammer1991voronoi}, K-means clustering, and Felzenszwalb graph-based segmentation on MI-PMR and ISIC2018 datasets. Felzenszwalb graph-based segmentation achieves the best performance and efficiency, benefiting from its appearance-driven partition mechanism. It adaptively constructs regions based on local appearance similarity by considering intensity differences and boundary information, thereby preserving homogeneous anatomical structures and local imaging characteristics. Moreover, the segmentation is performed offline before training, avoiding additional computational overhead during optimization.
In contrast, Voronoi-based partitioning generates regions according to the spatial proximity between pixels and predefined seeds, making it a geometry-driven strategy. Such purely spatial partitioning cannot effectively preserve local anatomical structures, potentially introducing inappropriate styles into the style statistics. K-means clustering groups features based on similarity in the clustering space. However, its effectiveness depends on the quality of feature representations, which are unreliable during early training due to insufficiently discriminative features. Furthermore, iterative clustering introduces considerable computational costs, especially for high-resolution medical images.

\subsection{Analysis of Stratum Prior Estimation}
We adopt the Normalized Weighted Geometric Mean (NWGM)~\cite{xu2015show} to approximate the backdoor intervention:
\begin{equation}
	\begin{aligned}
		\sum_{s\in\mathcal{B}}P\big(Y\mid (X,s)\big)P(s)
		&=
		\sum_{i=1}^{M}P\big(Y\mid (X,s_i)\big)P(s_i)\\
		&\overset{\text{NWGM}}{\approx}
		P\Big(Y\ \Big|\ \sum_{i=1}^{M} (X,s_i)\,P(s_i)\Big),
	\end{aligned}
	\label{eq:appendix_fsi_approximation}
\end{equation}

To investigate the effect of different strategies for estimating the stratum prior $P(s_i)$, we compare the proposed episode-adaptive inverse similarity weighting with alternative prior estimation schemes, including uniform weighting and conventional cosine similarity weighting. 
\begin{center}
	\begin{minipage}{\linewidth}
		
		\centering
		\footnotesize
		\setlength{\tabcolsep}{6pt}
		\begin{tabular}{lccc}
			\toprule
			\textbf{Variant} & \textbf{MI-PMR} & \textbf{ISIC2018}  \\
			\midrule
			Uniform & 51.13 & 53.27  \\
			Cosine similarity& 52.39 & 54.88 \\
			negative-cosine weighting & \textbf{54.05} & \textbf{56.21} \\
			\bottomrule
		\end{tabular}
		\captionof{table}{Comparison of different prior estimation strategies.}
		\label{tab:prior_est}
	\end{minipage}
\end{center}

As shown in Table~\ref{tab:prior_est}, our strategy achieves the best performance. Compared with conventional cosine similarity weighting, our negative-cosine weighting assigns lower weights to styles that are highly similar to the current episode while emphasizing more distinct styles. This encourages the aggregated style to deviate from the original episode style, thereby generating more diverse style interventions and improving the robustness against style-dependent biases. In contrast, uniform weighting treats all style strata equally, causing the aggregated style to be dominated by the overall bank distribution and reducing the diversity of the synthesized styles, which limits the effectiveness of style intervention.

\subsection{Comparison with MixStyle}

We compared SCI with MixStyle~\cite{zhou2024mixstyle}, a baseline that mixes feature statistics for style augmentation. Both variants used causal representation alignment (CRA). SCI used the Style Confounder Bank (SCB) and Feature-level Style Intervention (FSI) in place of style mixing.

\begin{center}
    \begin{minipage}{\columnwidth}
        \centering
        \small
        \setlength{\tabcolsep}{3pt}

        \begin{tabular}{@{}llcccc@{}}
            \toprule
            Variant & Strategy & CRA & MI-PMR & ISIC2018 & \shortstack{Chest\\X-Ray} \\
            \midrule
            MixStyle & Mix & \ding{51} & 50.27 & 52.23 & 81.66 \\
            SCI & SCB + FSI & \ding{51} & \textbf{54.05} & \textbf{56.21} & \textbf{85.70} \\
            \bottomrule
        \end{tabular}
    \end{minipage}
            \captionof{table}{Comparison with MixStyle on the three target domains. Dice similarity coefficient (DSC) is reported in percent.}
    \label{tab:appendix_mixstyle}
\end{center}

SCI improved DSC over MixStyle by 3.78, 3.98, and 4.04 percentage points on MI-PMR, ISIC2018, and Chest X-Ray, respectively.

\subsection{Additional Segmentation Metrics}

We compared SCI with MPA~\cite{nie2026cross} using pixel accuracy, specificity, the 95th-percentile Hausdorff distance (HD95), and average symmetric surface distance (ASSD). The two distance metrics complement the pixel-level measures by characterizing how closely predicted boundaries match the reference boundaries.

\begin{center}
    \begin{minipage}{\columnwidth}
        \centering
        \small

        \begin{tabular}{@{}lrrrr@{}}
            \toprule
            Method & Acc.$\uparrow$ & Spe.$\uparrow$ & HD95$\downarrow$ & ASSD$\downarrow$ \\
            \midrule
            \multicolumn{5}{@{}l}{\emph{MI-PMR}} \\
            MPA & 0.9345 & 0.9390 & 41.07 & 6.52 \\
            SCI & \textbf{0.9701} & \textbf{0.9864} & \textbf{34.47} & \textbf{6.16} \\
            \addlinespace
            \multicolumn{5}{@{}l}{\emph{ISIC2018}} \\
            MPA & 0.7991 & 0.8447 & 100.34 & 25.98 \\
            SCI & \textbf{0.8076} & \textbf{0.8493} & \textbf{96.65} & \textbf{25.00} \\
            \addlinespace
            \multicolumn{5}{@{}l}{\emph{Chest X-Ray}} \\
            MPA & 0.9250 & \textbf{0.9568} & 37.57 & 5.31 \\
            SCI & \textbf{0.9402} & 0.9556 & \textbf{32.86} & \textbf{5.04} \\
            \bottomrule
        \end{tabular}
    \end{minipage}
            \captionof{table}{Additional segmentation metrics on the three target domains. Acc.\ denotes accuracy and Spe.\ denotes specificity. Bold indicates the better result for each dataset and metric.}
    \label{tab:appendix_additional_metrics}
\end{center}
As shown in Table~\ref{tab:appendix_additional_metrics}, SCI performed better in 11 of the 12 dataset--metric comparisons. It achieved higher accuracy and lower HD95 and ASSD on all three datasets. On the Chest X-Ray dataset, SCI's specificity was 0.9556, compared with 0.9568 for MPA.

\begin{figure*}[t]
	\centering
	\includegraphics[width=0.73\linewidth]{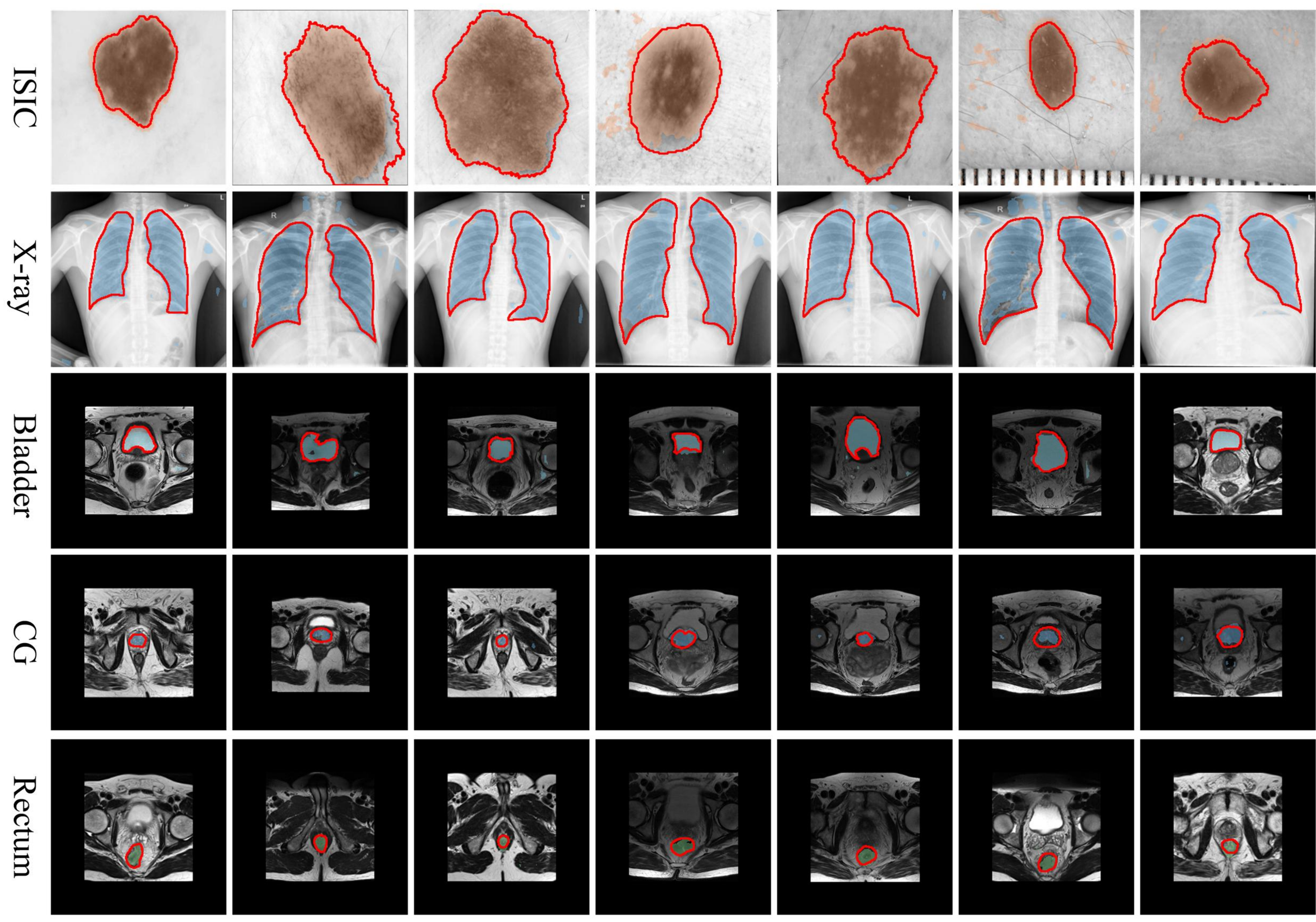}
	\caption{More visualization results on target-domain datasets. The red contours represent the ground-truth boundaries.}
	\label{fig:vis}
\end{figure*}

\subsection{Inference Efficiency}

During inference, SCI uses only the style-intervention branch to predict the query mask. We compared SCI with MPA~\cite{nie2026cross} and DSM~\cite{zhu2025cross} in terms of parameter count, floating-point operations (FLOPs), and inference throughput.

\begin{center}
    \begin{minipage}{\columnwidth}
        \centering
        \small

        \begin{tabular}{@{}lrrr@{}}
            \toprule
            Method & Params (M)$\downarrow$ & FLOPs (G)$\downarrow$ & FPS$\uparrow$ \\
            \midrule
            MPA & 27.66 & 61.97 & 51.28 \\
            DSM & 65.58 & 526.50 & 15.03 \\
            SCI & 36.12 & 495.19 & 31.30 \\
            \bottomrule
        \end{tabular}
    \end{minipage}
            \captionof{table}{Comparison of model parameter counts, computational cost, and inference throughput. FPS denotes frames per second.}
    \label{tab:appendix_efficiency}
\end{center}

SCI processed 31.30 frames per second, approximately 2.08 times the throughput of DSM, and used fewer parameters and FLOPs. MPA achieved the highest throughput and the lowest parameter count and FLOPs in this comparison.

\subsection{Additional Qualitative Results}

Figure~\ref{fig:vis} shows additional segmentation examples on the target domains.

\FloatBarrier
\putbib[aaai2027]
\end{bibunit}

\end{document}